\documentclass[11pt]{article}

\usepackage[margin=1in]{geometry}
\usepackage{amsmath,amssymb,amsthm}
\usepackage{booktabs}
\usepackage{graphicx}
\usepackage{xcolor}
\usepackage{tikz}
\usetikzlibrary{positioning,arrows.meta,fit,calc,backgrounds,shadows.blur,decorations.pathreplacing,matrix}
\usepackage{hyperref}
\usepackage{natbib}
\usepackage{enumitem}
\usepackage{multirow}

\title{What Attention Attends to in Hyperbolic PDE Operator Learning with PITT}
\author{Shuyang Xiang}
\date{}

\begin{document}
\maketitle

\begin{abstract}

Transformers such as the Physics-Informed Token Transformer (PITT) are
increasingly applied to time-dependent PDEs, yet what their attention
actually does, or whether it is even used, is rarely tested. Attention maps
offer only correlational evidence: a model can achieve comparable accuracy
while ignoring attention. We therefore intervene directly on the attention
mechanism of a lightweight grid-token variant of PITT on inviscid Burgers
and variable-coefficient linear advection, testing whether it performs
characteristic backtracking, that is, attending upstream along the characteristic
line. On multi-jump Burgers, blocking attention to the characteristic key
set raises the $L_1$ error $57$--$263\times$ more than blocking a
mass-matched control, and the attended offset correlates with the
backtracking displacement (Spearman $\rho=+0.608\pm0.091$ over three
seeds). Tracking is however bounded: on single Riemann problems it is
partial, with causal dependence but contracted offset magnitude. On
single Riemann problems we rule out a diagnostic artifact, but the
residual contraction remains unattributed. On
variable-coefficient advection it is strong at large gaps but reverses
sign at short gaps; under the pre-registered criterion the overall verdict
is negative. Moreover, attention does not reduce error relative to a
parameter-matched convolution: the learned model nearly matches the
convolution control in $L_1$ on Burgers. The contribution is given as a
causal, scenario- and gap-bounded account of characteristic-line
backtracking rather than an accuracy gain.

\end{abstract}
\section{Introduction}
\label{sec:intro}
Attention-based architectures are increasingly used to learn solution
operators of time-dependent PDEs~\cite{li2022oformer,hao2023gnot,wu2024transolver},
and a growing line of work equips them with physical priors, including
characteristic coordinates, conservation constraints, and time
conditioning~\cite{lorsung2024pitt,braganeto2022cinn,clinn2025}. The implicit
hope is that attention will then learn physically meaningful dependencies.
However, whether this actually happens is largely untested, and the question
has two parts. First, does the model use attention at all, or could it reach
similar accuracy without it? Second, if it does, where does it look?

For hyperbolic conservation laws, the second part has a sharp answer. In
smooth regions, the solution at point $(t,x)$ is carried along the characteristic
line from earlier times, so a physically faithful attention head should read
from the upstream points on that line. This is different from concentrating
near shocks, which only localizes the discontinuity itself and says nothing about
where information comes from. Telling these two behaviors apart cannot be done
by inspecting attention maps, which are only correlational and cannot establish
that attention is used. Instead, it requires intervening on attention and
measuring the effect on the prediction.

We therefore intervene directly on attention in PITT-lite, a lightweight
grid-token variant of the Physics-Informed Token Transformer (PITT), and test
whether it performs characteristic backtracking on two hyperbolic conservation
laws: inviscid Burgers' equation and variable-coefficient linear advection.
As a first check on the first question, we compare against a matched
convolution baseline (same backbone, attention replaced by a $k9$ convolution). 
Attention matches contributing a wider receptive field
and characteristic-aligned selection rather than lower error
(Section~\ref{sec:baseline}).

\paragraph{Attention tracks characteristic lines causally on inviscid Burgers.}
We establish this claim with a suite of interventions. For multi-jump
inviscid Burgers, masking the characteristic key set $S_{\text{char}}$ (defined in
Section~\ref{sec:diag}) raises the
$L_1$ error $57$--$263\times$ more than masking a control set $S_{\text{ctrl}}$
that carries the same total attention weight. Consistently, in the unmodified
model, attention is concentrated on $S_{\text{char}}$: $\approx40\%$ of the
top-16 attention keys fall in it, against $5.5\%$ expected under uniform
attention, and the attended offset correlates with the backtracking
displacement (Spearman $\rho=+0.608\pm0.091$ across three seeds). This is not
shock detection: $S_{\text{char}}$ overlaps a shock-position mask
$S_{\text{phys}}$ by only $12$--$15\%$.

\paragraph{The tracking depends on the scenario and the prediction horizon.}
We report where the effect holds and where it does not. On single Riemann
problems (periodic shock and rarefaction), masking sensitivity and attention
concentration hold in all three seeds, while the offset correlation degenerates
because the displacement field $d$ is piecewise constant with two plateaus; a
pre-specified alternative criterion shows \emph{partial} tracking (correct
direction, $30$--$60\%$ of the full backtracking displacement, not scaling with
the gap). On variable-coefficient advection, the pre-specified rank-correlation
test gives a \emph{negative} verdict: tracking is strong for gaps $9$--$32$
($\rho=+0.72$ to $+0.78$) and reverses sign for gaps $1$--$8$ ($\rho=-0.69$ to
$-0.85$), with a smooth zero crossing around gaps $10$--$13$ shared by all
three seeds. We treat this as a boundary of the effect, not as a failure of
the model.

\paragraph{Contributions.}
\begin{itemize}
\item We formulate a causal intervention suite for attention in hyperbolic
PDE operator learning: masking the characteristic key set $S_{\text{char}}$
against a mass-matched control $S_{\text{ctrl}}$, with and without
renormalization. Together, we have done a set of pre-registered checks defined and
evaluated in Section~\ref{sec:interventions}.
\item We show that multi-jump Burgers attention tracks characteristics
causally, with the effect surviving a shock-position control. Two of three
seeds satisfy the full set of checks, and the third fails only through a
near-zero control denominator that we diagnose as a statistical artifact.
\item We show that single Riemann problems exhibit \emph{partial} tracking:
the masking and concentration checks pass in all seeds, while the per-query
correlation check fails because piecewise-constant $d$ degenerates the
Spearman statistic, and a pre-registered alternative criterion confirms
direction-correct but magnitude-contracted tracking.
\item We show that variable-coefficient advection has a gap-dependent
tracking boundary, with strong tracking at large gaps, sign reversal at
small gaps, and a smooth zero crossing shared across seeds.
\item We separate characteristic tracking from shock localization through the
$S_{\text{char}}$/$S_{\text{phys}}$ overlap, and we probe whether a pure
translation kernel explains the effect by comparing against a
parameter-matched $k9$ convolution on variable-coefficient advection, and
find the comparison inconclusive at short gaps.
\end{itemize}
\paragraph{Scope and non-claims.}
We study two hyperbolic conservation laws in this work. We do not claim
universality across PDE families, nor that attention outperforms convolution
in general (on Burgers it matches the matched $k9$ baseline, and the advection
advantage is scenario-specific). On single Riemann problems, partial tracking is not a diagnostic artifact: a per-plateau gap-scaling slope test excludes the tie-degeneracy explanation in all three seeds ($\beta_s=0.15$--$0.57$, $R_s=0.29$--$0.80$, sign ratio $0.78$--$0.93$). Whether the remaining contraction reflects capacity/optimization, architecture-specific routing, or a task-intrinsic limit remains unresolved. Weight-space oracle interventions fail their positive control on multi-jump Burgers ($3.7$--$25\times$ damage), so the associated headroom estimates are invalid; we therefore report an inconclusive attribution rather than a new claim. A value-oracle intervention would require a new pre-registered experiment.
On single Riemann data the per-query displacement is piecewise
constant, so the pre-registered per-query correlation criterion degenerates
and the alternative criterion measures only aggregate direction and magnitude
ratio; the follow-up slope test bypasses this degeneration but does not by itself attribute the residual contraction.
\section{Related Work}
\label{sec:related}

\paragraph{Neural operators and transformers for PDEs.}
Neural operators learn maps between function spaces, with the Fourier Neural
Operator (FNO)~\cite{li2021fno} and DeepONet~\cite{lu2021deeponet} as the
standard references. Attention-based solvers followed, including the Galerkin
and Fourier Transformers~\cite{cao2021choose}, the operator transformer of
Li et al.~\cite{li2022oformer}, GNOT~\cite{hao2023gnot}, and
Transolver~\cite{wu2024transolver}. These works study accuracy and scaling;
they do not test whether the learned attention is what produces the
prediction.

\paragraph{Physics-informed transformers.}
The Physics-Informed Token Transformer (PITT)~\cite{lorsung2024pitt}
tokenizes the governing equation and uses the resulting embedding, together
with linear-attention blocks on top of a neural operator, to learn a
numerical update. Its authors report that it outperforms neural operator
baselines and extracts physically relevant information from the equation.
Our model, PITT-lite, keeps the idea of a physics-conditioned attention
update but takes grid points, not equation symbols, as tokens. Our question
is different from theirs: not whether the physics prior improves accuracy,
but whether the attention it conditions actually uses the dependency
structure of the PDE.

\paragraph{Attention as explanation, and causal interventions.}
Whether attention weights explain a model's output is debated in NLP.
Jain and Wallace~\cite{jain2019attention} found that attention is often
uncorrelated with other importance measures and can be altered without
changing predictions; Serrano and Smith~\cite{serrano2019attention}
reached a similar conclusion by modifying attention weights; Wiegreffe and
Pinter~\cite{wiegreffe2019not} countered that the answer depends on the
definition of explanation and proposed controls such as a uniform-attention
baseline. Our interventions follow the same logic (replace, mask, or shuffle
attention and measure the effect), and we adopt two of its lessons: compare
against a matched control, and check whether attention is needed at all.
Causal mediation analyses of this kind have also been used to identify the
components that causally drive model behavior~\cite{vig2020causal}.
We are not aware of a comparable intervention study for attention in PDE
solvers; here the target has an independent, analytic answer
(the characteristic line), which NLP settings usually lack.

\paragraph{Characteristics and conservation laws in learned solvers.}
For hyperbolic problems, the method of characteristics gives an exact
description of how information travels. Characteristics-informed neural
networks~\cite{braganeto2022cinn} hard-wire a characteristic layer into the
network; conservation-law-informed networks~\cite{clinn2025} build
boundedness, the implicit solution form, and the Rankine--Hugoniot
condition into the architecture and loss; and neural operators such as
LGNO~\cite{lgno2026} combine local and global components to handle shocks
in conservation laws. These methods put characteristic or shock structure
into the model by design. We do the opposite: we leave the model free, and
ask whether attention discovers characteristic structure on its own, and
how far that discovery goes.


\section{Problem Setup and Method}
\label{sec:method}

This section fixes the setting and the instruments used throughout the
paper. We first specify the prediction task, the data, and the evaluation
conventions (Section~\ref{sec:task}), then describe the grid-token model
(Section~\ref{sec:model}) and the controls it is compared against
(Section~\ref{sec:controls}). Section~\ref{sec:diag} defines the attention
diagnostics that locate the characteristic target,
Section~\ref{sec:interventions} introduces the intervention suite, and
Section~\ref{sec:criteria} states the pre-registered criteria used to
judge tracking.

\subsection{Task and data}
\label{sec:task}

\paragraph{Task.}
We consider the one-step operator-learning setting for a hyperbolic
conservation law: given a short history and a target time offset, the
model predicts the solution field at that offset. Concretely, the input is
the three frames $u(t_{k-2},\cdot)$, $u(t_{k-1},\cdot)$, $u(t_k,\cdot)$
together with a gap $\tau-t_k$, and the output is the field
$u(\tau,\cdot)$ regressed in one shot, with no autoregression.
We use three history frames as a minimal temporal context that lets the
model infer local speed and trend while keeping the token feature size
small, so this is a design choice rather than a claim of optimality.

\paragraph{Teacher and loss.}
The teacher is a WENO5-JS reconstruction with the exact Godunov flux
\cite{jiang1996weno} and SSP-RK3 time integration \cite{shu1988ssp} for the
inviscid periodic Burgers equation $u_t+(u^2/2)_x=0$ on $[0,1)$ with
$N_x=128$ grid points and frame spacing one CFL step, $DT=1/384$
($DT/DX=1/3$). Burgers solutions form shocks in finite time, so we use an
entropy-consistent, essentially non-oscillatory shock-capturing scheme that
keeps discontinuities sharp without spurious oscillations or the excessive
diffusion of a first-order flux. 

The $128$-point grid gives one token per
grid point, matching the model's sequence length while resolving shocks over
a few cells. The step is set by the global amplitude bound
$|u|\le u_{\max}=1.5$ via
$DT=\mathrm{CFL}\,DX/u_{\max}=0.5\cdot(1/128)/1.5=1/384$, so a single step
size is stable for every sample (the CFL based on $f'(u)=u$ is $0.5$, whereas
$DT/DX=1/3$); one step per frame fixes the unit of the gap and keeps
trajectories short ($64\,DT\approx0.167$). The loss and every reported
error are the spatial-point $L_1$ MAE,
\begin{equation}
  \mathcal{L}_1(\hat u,u)=\frac{1}{N_x}\sum_{i=1}^{N_x}
  \lvert \hat u(x_i)-u(x_i)\rvert ,
\end{equation}
not multiplied by $\Delta x$. We use $L_1$ rather than $L_2$ because the
targets are weak solutions with shocks: a small misplacement of a
discontinuity produces an $O(1)$ pointwise error over the shock width,
which $L_2$ squares and over-penalizes, whereas $L_1$ matches the
contraction metric natural for scalar conservation laws and treats
shock-position error linearly. Normalized errors divide the $L_1$ MAE by a
fixed field scale, the amplitude bound $u_{\max}=1.5$ used when generating
the data (all initial conditions satisfy $|u_0|\le u_{\max}$); a fixed
scale, rather than a per-sample norm, keeps normalized errors comparable
across samples and scenarios.

\paragraph{Data.}
We index the time gap $\tau-t_k$ in units of the frame spacing $DT$:
gap $g$ asks the model to predict at $\tau=t_k+g\,DT$, so gap $1$ is one
CFL step ahead and gap $32$ is $32$ steps ahead. The split is designed to
separate interpolation from extrapolation. Among the $32$ candidate gaps
$\{1,..,32\}$, four ($\{7,8,19,20\}$) are held out as interpolation tests,
so $28$ training gaps remain; two larger gaps $\{48,64\}$ are held out as
extrapolation. The sample split is $800$ training, $160$ validation, $160$
in-distribution test, and $110$ special test samples; the special set
contains $50$ held-out single-Riemann rarefactions with constant left and
right states and $60$ five- and six-jump initial conditions that produce
strong shocks. Mechanism tests use the training-in gaps, with $\{48,64\}$
reported separately. The single-Riemann shock cases analyzed in
Section~\ref{sec:burgers} come from a separate in-distribution test set
generated with the same two-state constructor ($100$ shock trajectories,
generator seed $777001$), from which $80$ diagnostic shock samples are
drawn on the training-in gaps and shared across seeds.
 
\paragraph{Riemann-type initial data.}
The single-Riemann cases use a periodic two-state initial condition, not
the classical Riemann problem on the real line. On the periodic domain
$[0,1)$, the initial field is piecewise constant with one prescribed
interface at a location $x_0$ sampled uniformly from $[0,1)$:
$u_0(x)=u_L$ for $x<x_0$ and $u_0(x)=u_R$ for $x\ge x_0$. Periodicity
implies a second, reverse jump at the domain seam $x=0\equiv 1$, where the
state returns from $u_R$ to $u_L$; this seam jump is retained in the data.
We classify the case by the two spatial constant states: $u_L>u_R$ gives a
shock and $u_L<u_R$ gives a rarefaction. Over the main diagnostic range
(up to gap $32$, i.e. $32\,DT\approx0.083$), a characteristic travels at
most $|u|_{\max}\!\cdot 32\,DT \le 0.125$ from either jump, so interaction
between the two jumps is limited, though the two jumps are not assumed to
remain fully separated for all sampled $x_0$.

The single-Riemann and variable-coefficient diagnostics use the
training-in gaps for the main verdict and report $\{48,64\}$ separately.
The variable-coefficient analysis further splits the training-in gaps into
a short bin $\{1..6\}$ and a long bin $\{9..18,21..32\}$, referred to below
as the $1$--$8$ and $9$--$32$ bins. For variable-coefficient advection, we
use the same periodic grid and frame spacing but the linear PDE
$u_t+c(x)u_x=0$ with $c(x)=1+0.5\sin(2\pi x)$, analytic teacher
$u(x,\tau)=u_0(\phi_{-\tau}(x))$ computed by an RK4 flow map, and
multi-Fourier initial data
$u_0(x)=b+\sum_{j=1}^{J}a_j\sin(2\pi k_j x+\varphi_j)$ with
$J\in\{2,3,4\}$, $k_j\in\{1,\ldots,16\}$, and the same amplitude bound
$u_{\max}=1.5$ after rescaling.

\subsection{Model and controls}
\label{sec:model}

\begin{figure}[t]
\centering
\resizebox{\textwidth}{!}{%
\begin{tikzpicture}[
  font=\sffamily\footnotesize,
  >=Latex,
  feat/.style={draw, rounded corners=3pt, align=center, minimum height=9mm,
               minimum width=34mm, inner sep=3pt, line width=0.5pt},
  main/.style={draw, rounded corners=5pt, align=center, inner sep=5pt,
               line width=0.7pt},
  flow/.style={-{Latex[length=2.2mm,width=1.8mm]}, line width=0.8pt, draw=black!70},
  inarr/.style={-{Latex[length=2mm,width=1.6mm]}, line width=0.6pt, draw=black!55},
  lab/.style={font=\sffamily\scriptsize, text=black!70},
  node distance=4.5mm and 8mm
]

\node[feat, fill=blue!8,   draw=blue!45!black]   (hist)    {3 history values\\[-1pt]{\scriptsize $u(t_{k-2}),u(t_{k-1}),u(t_k)$}};
\node[feat, fill=orange!12,draw=orange!60!black, below=of hist] (time) {3 relative timestamps\\[-1pt]{\scriptsize frame times}};
\node[feat, fill=green!10, draw=green!45!black,  below=of time] (gap)  {scalar gap\\[-1pt]{\scriptsize $\tau-t_k$}};
\node[feat, fill=violet!10,draw=violet!55!black, below=of gap]  (fourier) {4 Fourier freqs.\\[-1pt]{\scriptsize absolute position}};

\node[lab, above=2mm of hist] (inlab) {per-grid-point input};

\node[main, fill=teal!6, draw=teal!55!black,
      right=14mm of $(hist.east)!0.5!(fourier.east)$,
      minimum height=48mm, minimum width=28mm, text width=24mm]
      (concat) {\textbf{Token features}\\[2pt]
                \textcolor{blue!55!black}{3} history\\
                \textcolor{orange!70!black}{+ 3} time\\
                \textcolor{green!45!black}{+ 1} gap\\
                \textcolor{violet!60!black}{+ 8} position\\[3pt]
                {\scriptsize $=15$ features}};

\foreach \n/\c in {hist/blue!55!black,time/orange!70!black,gap/green!45!black,fourier/violet!60!black} {
  \draw[inarr, draw=\c!70] (\n.east) -- (concat.west |- \n.east);
}

\node[main, fill=gray!4, draw=gray!55, right=10mm of concat,
      minimum height=48mm, minimum width=24mm, text width=22mm] (tokens)
      {\textbf{128 grid tokens}\\[4pt]
       \makebox[0pt][c]{\begin{tikzpicture}[scale=0.28, baseline={(0,0)}]
         \foreach \i/\col in {0/blue!25,1/teal!20,2/blue!20,3/teal!25,4/blue!18,5/teal!20,6/blue!25,7/teal!18} {
           \filldraw[fill=\col, draw=gray!60, line width=0.2pt] (\i,0) rectangle ++(0.85,0.85);
         }
         \node[font=\tiny\sffamily, text=gray!70] at (3.8,-0.55) {$\cdots$};
         \foreach \i/\col in {9/blue!20,10/teal!25} {
           \filldraw[fill=\col, draw=gray!60, line width=0.2pt] (\i+0.8,0) rectangle ++(0.85,0.85);
         }
       \end{tikzpicture}}\\[3pt]
       {\scriptsize one token per grid point}};

\node[main, fill=cyan!7, draw=cyan!55!black, right=10mm of tokens,
      minimum height=48mm, minimum width=26mm, text width=24mm]
      (proj) {\textbf{Linear projection}\\[5pt]
              {\scriptsize $15 \rightarrow d_{\mathrm{model}}$}\\[2pt]
              $d_{\mathrm{model}}=128$};

\node[main, fill=red!5, draw=red!45!black, right=10mm of proj,
      minimum height=48mm, minimum width=46mm, text width=42mm]
      (attn) {\textbf{2$\times$ mixing block}\\[2pt]
              {\scriptsize 4 heads, residual + FFN, $d=128$}\\[4pt]
              \makebox[0pt][c]{\begin{tikzpicture}[scale=0.34]
                \filldraw[fill=red!10,draw=red!40!black,rounded corners=1pt] (0,0) rectangle (5.8,0.9);
                \node[font=\tiny\sffamily] at (2.9,0.45) {mixing + FFN};
                \filldraw[fill=red!10,draw=red!40!black,rounded corners=1pt] (0,1.2) rectangle (5.8,2.1);
                \node[font=\tiny\sffamily] at (2.9,1.65) {mixing + FFN};
                \draw[-{Latex[length=1.2mm]}, gray!70] (2.9,0.9) -- (2.9,1.2);
              \end{tikzpicture}}\\[4pt]
              {\scriptsize\textcolor{red!55!black}{\textbf{learned}} / uniform attn}\\[-1pt]
              {\scriptsize pointwise MLP / conv $k{=}9$}};

\node[lab, above=1.5mm of attn, text=red!45!black] (ctrlab) {shared backbone, swapped mixing};

\node[main, fill=yellow!10, draw=yellow!55!black, right=10mm of attn,
      minimum height=48mm, minimum width=26mm, text width=24mm]
      (out) {\textbf{Output field}\\[5pt]
             $u(\tau,\cdot)$\\[3pt]
             {\scriptsize 128 grid values}};

\draw[flow] (concat) -- (tokens);
\draw[flow] (tokens) -- (proj);
\draw[flow] (proj) -- (attn);
\draw[flow] (attn) -- (out);

\node[below=3mm of attn, font=\sffamily\scriptsize, text=black!70,
      draw=black!20, rounded corners=2pt, fill=white, inner sep=2pt] (params)
      {398{,}977 parameters total};

\begin{scope}[on background layer]
  \node[fit=(inlab)(hist)(fourier)(out)(params)(ctrlab), fill=black!2, draw=black!10,
        rounded corners=6pt, inner sep=5mm] {};
\end{scope}

\end{tikzpicture}%
}
\caption{PITT-lite architecture and controls. Each of the 128 grid points is
represented as a token whose features combine local history values, relative
frame timestamps, the prediction gap, and absolute Fourier position features.
The tokens are linearly projected and processed by two mixing blocks with the
same backbone. The learned model uses linear self-attention; controls replace
the mixing sublayer with uniform attention, a pointwise MLP, or a periodic
conv($k{=}9$) layer.}
\label{fig:pitt-lite-arch}
\end{figure}
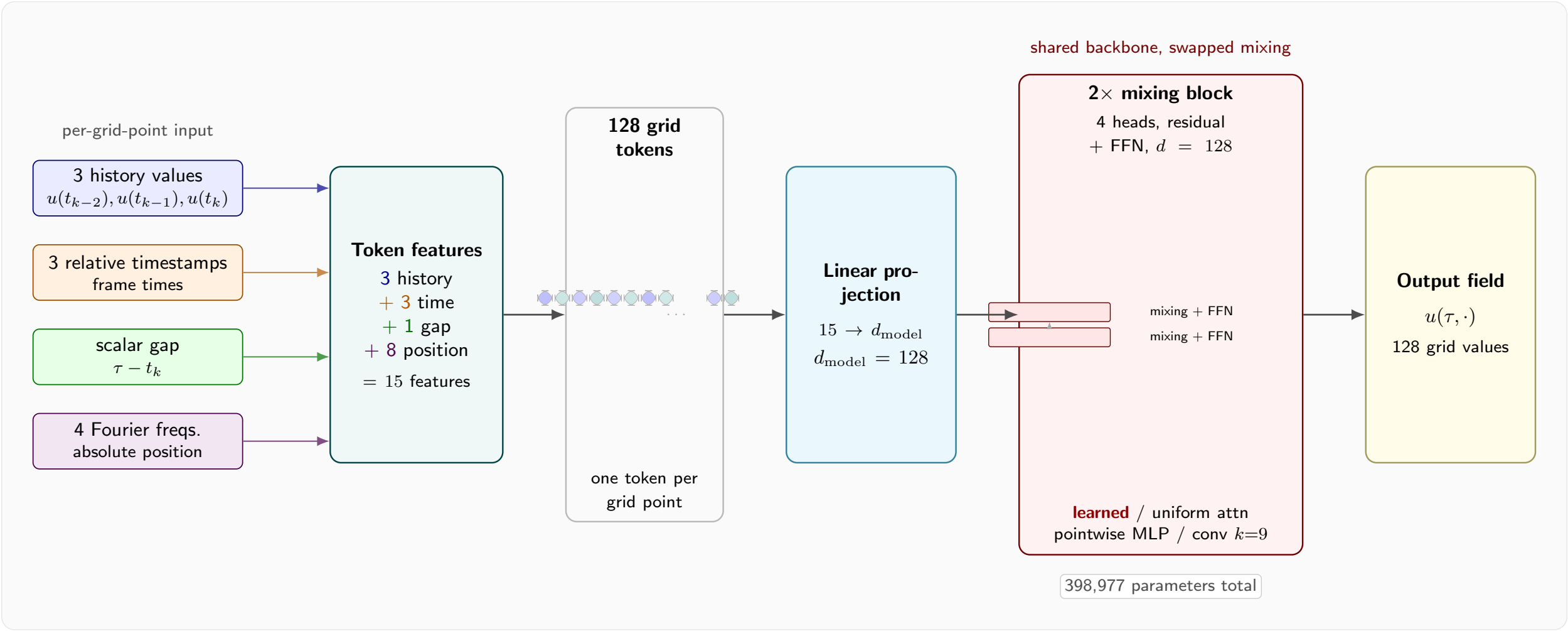

The learned model is a grid-token variant of the Physics-Informed Token
Transformer~\cite{lorsung2024pitt}: tokens are grid points rather than
equation symbols, and the attention blocks are linear-attention blocks on
top of a neural-operator backbone. The main configuration uses two
layers, four attention heads, hidden width $d_{\text{model}}=128$, and
128 grid-point tokens per sample. Each token concatenates the three
history values at that grid point, the three relative frame timestamps,
the scalar gap, and four Fourier frequencies of the absolute grid
position, giving 15 input features. These are linearly projected to the
128-dimensional token embedding; the history frames are therefore fused
into token features rather than embedded as separate token axes. The
configuration has $398{,}977$ parameters. The architecture is shown in
Figure~\ref{fig:pitt-lite-arch}.

\paragraph{Controls.}
\label{sec:controls}
We compare against three controls that share the backbone above: uniform
attention, a pointwise no-attention model, and a no-attention convolution
with kernel size $9$. The convolution control is parameter-matched
($397{,}799$ parameters). In the fixed-budget $200$- and $400$-epoch
comparisons it is retrained under the same no-early-stopping schedule as
the learned model; the original $60$-epoch checkpoint is used only as the
underfitting reference in Section~\ref{sec:boundaries}.

\subsection{Diagnostics and tests}
\label{sec:diag}

\paragraph{Characteristic target and attention offset.}
To quantify where attention reads, we summarize the layer- and
head-averaged attention weights by a circularly weighted mean on the
periodic domain, giving a center $c_i$ and an offset
$\delta_i=c_i-i$ folded to $[-64,64)$ cells. A physically faithful
attention head would read from the upstream point on the characteristic
line. For a query at grid point $i$, we therefore backtrack along the
characteristic by the gap,
\begin{equation}
  d_i = -v_i \cdot \text{gap} \cdot (DT/DX),
\end{equation}
in grid units, where $v_i$ is the characteristic speed at grid point $i$:
$v_i = u_i$ for inviscid Burgers, where $u_i$ is the value of the most
recent history frame at grid point $i$, and $v_i = c(x_i)$ for
variable-coefficient advection. The sign indicates the upstream
direction. The landing cell is $\ell_i=\mathrm{wrap}(i+\mathrm{round}(d_i))$, and the
characteristic set for query $i$ is $S_{\text{char},i}=\ell_i\pm3$ cells
on the periodic grid, seven keys in total; a $\pm2$ window is reported
only descriptively. 

We write further $S_{\text{char}}$ for the union of
$S_{\text{char},i}$ over all queries $i$ in a sample, and all masking
interventions are applied per query to its own $S_{\text{char},i}$.

To calibrate the offset against a displacement that is unrelated to the
sample's own history, we use a cross-sample surrogate: the attention and
offset $\delta_i$ are computed unchanged, but the displacement $d_i$ is
recomputed with the surrogate speed $v_i'$: for Burgers, $v_i'=u_i'$ from
another sample's most recent history frame at the same gap, giving $d_i'$
and the null correlation $\rho_{\text{null}}=\mathrm{corr}(\delta_i,d_i')$;
for variable-coefficient advection, where $v_i=c(x_i)$ is fixed across
samples, the null instead correlates $\delta_i$ with a circularly shifted
copy of $d$. For the Burgers cross-sample surrogate, the partner is the
cyclic next sample in list order with the same gap value (excluding the
sample itself); if no other same-gap sample exists, that sample's null is
skipped and counted. We report $\rho_{\text{null}}$ as the median of the
resulting per-sample correlations, with a paired bootstrap $95\%$ CI over
sample indices (matching the reporting for $\rho$); the same reporting
procedure is used for every scenario and gap group.

A separate shock-exclusion diagnostic asks whether the offset survives
away from discontinuities. For each seed, scenario, and gap group, we
average the baseline attention over samples, layers, heads, and queries
into a periodic kernel $K_{\text{att}}[d]$ of signed relative distance
$d$, and define the coverage radius $r_{90}$ as the smallest $r$ with
$\sum_{|d'|\le r}K_{\text{att}}[d']\ge0.9$, i.e.\ the radius that
contains $90\%$ of the attention mass. The shock is located by the
maximum adjacent jump, with threshold $0.2$ and an $\arg\max|\Delta u|$
fallback. Only queries at cyclic distance $>r_{90}$ from the detected
shock are used in this diagnostic; the top-$16$ and offset-correlation
diagnostics instead use all 128 queries.

\definecolor{charBlue}{HTML}{0072B2}     
\definecolor{attOrange}{HTML}{D55E00}    
\definecolor{shockRed}{HTML}{CC79A7}     
\definecolor{nullGray}{HTML}{666666}     
\definecolor{gridBg}{HTML}{F7F9FB}       
\definecolor{safeGreen}{HTML}{009E73}    

\begin{figure}[t]
\centering
\resizebox{\textwidth}{!}{%
\begin{tikzpicture}[
    font=\sffamily\small,
    >=Stealth,
    cell/.style={draw=black!35, fill=white, minimum width=0.42cm, minimum height=0.42cm, inner sep=0pt},
    panel/.style={draw=black!20, fill=gridBg, rounded corners=6pt, inner sep=10pt}
]

\begin{scope}[local bounding box=panelA]
    \node[anchor=west, font=\sffamily\bfseries\normalsize] at (-0.5, 4.7)
        {(a) Characteristic Backtracking vs. Attention Offset (Periodic Domain)};

    \node[anchor=east, font=\sffamily\bfseries, text=black!75] at (-0.25, 3.6) {Query ($t$)};
    \node[anchor=east, font=\sffamily\bfseries, text=black!75] at (-0.25, 1.3) {History ($t - \text{gap}$)};

    \draw[dashed, black!30] (0, 0.3) -- (0, 4.1);
    \draw[dashed, black!30] (10.5, 0.3) -- (10.5, 4.1);
    \node[font=\scriptsize, text=black!45] at (0, 0.05) {$0$};
    \node[font=\scriptsize, text=black!45] at (10.5, 0.05) {$N$ (periodic wrap)};

    \foreach \x [count=\i] in {0.42, 0.84, ..., 10.08} {
        \node[cell] (q\i) at (\x, 3.6) {};
    }
    \node[cell, fill=black!85, draw=black] (qi) at (18*0.42, 3.6) {};
    \node[above=2pt of qi, font=\scriptsize\bfseries] {Query $i$};

    \foreach \x [count=\i] in {0.42, 0.84, ..., 10.08} {
        \node[cell] (h\i) at (\x, 1.3) {};
    }

    \foreach \k in {5,...,11} {
        \node[cell, fill=charBlue!22, draw=charBlue!80] at (\k*0.42, 1.3) {};
    }
    \node[cell, fill=charBlue, draw=charBlue!90!black] (li) at (8*0.42, 1.3) {};

    \draw[decorate, decoration={brace, amplitude=4pt, mirror}, thick, charBlue]
        (4.55*0.42, 1.02) -- (11.45*0.42, 1.02)
        node[midway, below=4pt, font=\scriptsize, text=charBlue, align=center] {
            $\mathbf{\ell_i} = \mathrm{wrap}(i + \mathrm{round}(d_i))$\\[1pt]
            $S_{\text{char},i}$ ($7$ cells: $\ell_i \pm 3$)
        };

    \draw[thick, attOrange, fill=attOrange!22, fill opacity=0.65, smooth]
        plot[domain=1.8:7.4, samples=80]
        (\x, {1.52 + 0.85*exp(-1.7*(\x - 4.62)^2)});

    \draw[very thick, attOrange, dashed] (4.62, 1.3) -- (4.62, 2.55);
    \fill[attOrange] (4.62, 1.3) circle (2.5pt);
    \node[anchor=west, font=\scriptsize\bfseries, text=attOrange] at (4.72, 2.52) {Attn center $c_i$};

    \draw[->, very thick, charBlue]
        (qi.south) to[out=-125, in=60] (li.north);
    \node[anchor=east, font=\scriptsize\bfseries, text=charBlue, align=right] at (4.35, 2.95)
        {Physical backtrack\\$d_i = v_i \cdot \text{gap} \cdot \frac{\Delta T}{\Delta X}$};

    \draw[dotted, black!60] (qi.south) -- (18*0.42, 1.85);
    \draw[<->, thick, attOrange] (4.62, 1.92) -- (18*0.42, 1.92)
        node[midway, above=0pt, font=\scriptsize\bfseries, text=attOrange, fill=gridBg, inner sep=1pt]
        {Learned offset $\delta_i = \mathrm{fold}(c_i - i)$};
\end{scope}

\begin{scope}[on background layer]
    \node[panel, fit=(panelA)] (boxA) {};
\end{scope}

\begin{scope}[shift={(0, -3.1)}, local bounding box=panelB]
    \node[anchor=west, font=\sffamily\bfseries\small] at (-0.3, 1.65)
        {(b) Null Calibration ($\rho_{\text{null}}$)};

    \node[draw=attOrange, fill=attOrange!12, rounded corners=3pt, minimum width=2.9cm, minimum height=0.7cm, align=center, font=\scriptsize]
        (deltaA) at (1.3, 0.8) {Sample $A$ offset\\$\mathbf{\delta}_i$ (unchanged)};

    \node[draw=nullGray, fill=white, rounded corners=3pt, minimum width=2.9cm, minimum height=0.85cm, align=center, font=\scriptsize]
        (surrD) at (1.3, -0.35) {Surrogate $\tilde{d}_i$\\{\tiny Burgers: next sample $v'_i$}\\{\tiny Advection: shifted $d$}};

    \node[draw=black!50, fill=white, rounded corners=3pt, minimum width=2.1cm, minimum height=1.2cm, align=center, font=\scriptsize]
        (rhoNull) at (4.35, 0.22) {$\rho_{\text{null}} = \mathrm{corr}(\delta_i, \tilde{d}_i)$\\{\tiny Median + 95\% CI}};

    \draw[->, thick, attOrange] (deltaA.east) -- (rhoNull.west |- deltaA.east);
    \draw[->, thick, nullGray] (surrD.east) -- (rhoNull.west |- surrD.east);
\end{scope}

\begin{scope}[on background layer]
    \node[panel, fit=(panelB)] (boxB) {};
\end{scope}

\begin{scope}[shift={(6.3, -3.1)}, local bounding box=panelC]
    \node[anchor=west, font=\sffamily\bfseries\small] at (-0.2, 1.65)
        {(c) Shock Exclusion Diagnostic ($d_{\text{shock}} > r_{90}$)};

    \node[font=\scriptsize\bfseries, text=shockRed!90!black] at (2.4, 1.15) {Shock ($\max \Delta u$)};

    \fill[safeGreen!22] (0, 0.45) rectangle (4.8, 0.85);
    \fill[shockRed!32] (1.6, 0.45) rectangle (3.2, 0.85);
    \draw[black!50] (0, 0.45) rectangle (4.8, 0.85);

    \draw[very thick, shockRed!90!black] (2.4, 0.32) -- (2.4, 0.98);

    \draw[<->, thick, shockRed!90!black] (1.6, 0.25) -- (2.4, 0.25)
        node[midway, below=-1pt, font=\scriptsize] {$r_{90}$};
    \draw[<->, thick, shockRed!90!black] (2.4, 0.25) -- (3.2, 0.25)
        node[midway, below=-1pt, font=\scriptsize] {$r_{90}$};

    \node[anchor=west, font=\scriptsize, text=shockRed!90!black] at (0.0, -0.32)
        {$\times$ Excluded: cyclic distance $\le r_{90}$ ($90\%$ attn mass)};
    \node[anchor=west, font=\scriptsize, text=safeGreen!80!black] at (0.0, -0.72)
        {$\checkmark$ Retained queries: cyclic distance $> r_{90}$};
\end{scope}

\begin{scope}[on background layer]
    \node[panel, fit=(panelC)] (boxC) {};
\end{scope}

\end{tikzpicture}%
}
\caption{\textbf{Overview of characteristic alignment and diagnostic metrics on the periodic grid.} \textbf{(a)} For each query point $i$, the circularly weighted attention mean defines the learned attention center $c_i$ and folded offset $\delta_i$ (orange). Physical backtracking by $d_i = v_i \cdot \text{gap} \cdot \Delta T / \Delta X$ yields the target landing cell $\ell_i$ and characteristic window $S_{\text{char},i} = \ell_i \pm 3$ (blue). \textbf{(b)} Cross-sample null calibration correlates $\delta_i$ against an unrelated surrogate displacement $\tilde{d}_i$ (computed from the next same-gap sample for Burgers or a circularly shifted $d$ for variable-coefficient advection) to obtain $\rho_{\text{null}}$. \textbf{(c)} Shock exclusion diagnostic isolates smooth-region behavior by evaluating only queries located beyond the $90\%$ attention mass radius $r_{90}$ from the detected discontinuity.}
\label{fig:characteristic_diagnostics}
\end{figure}
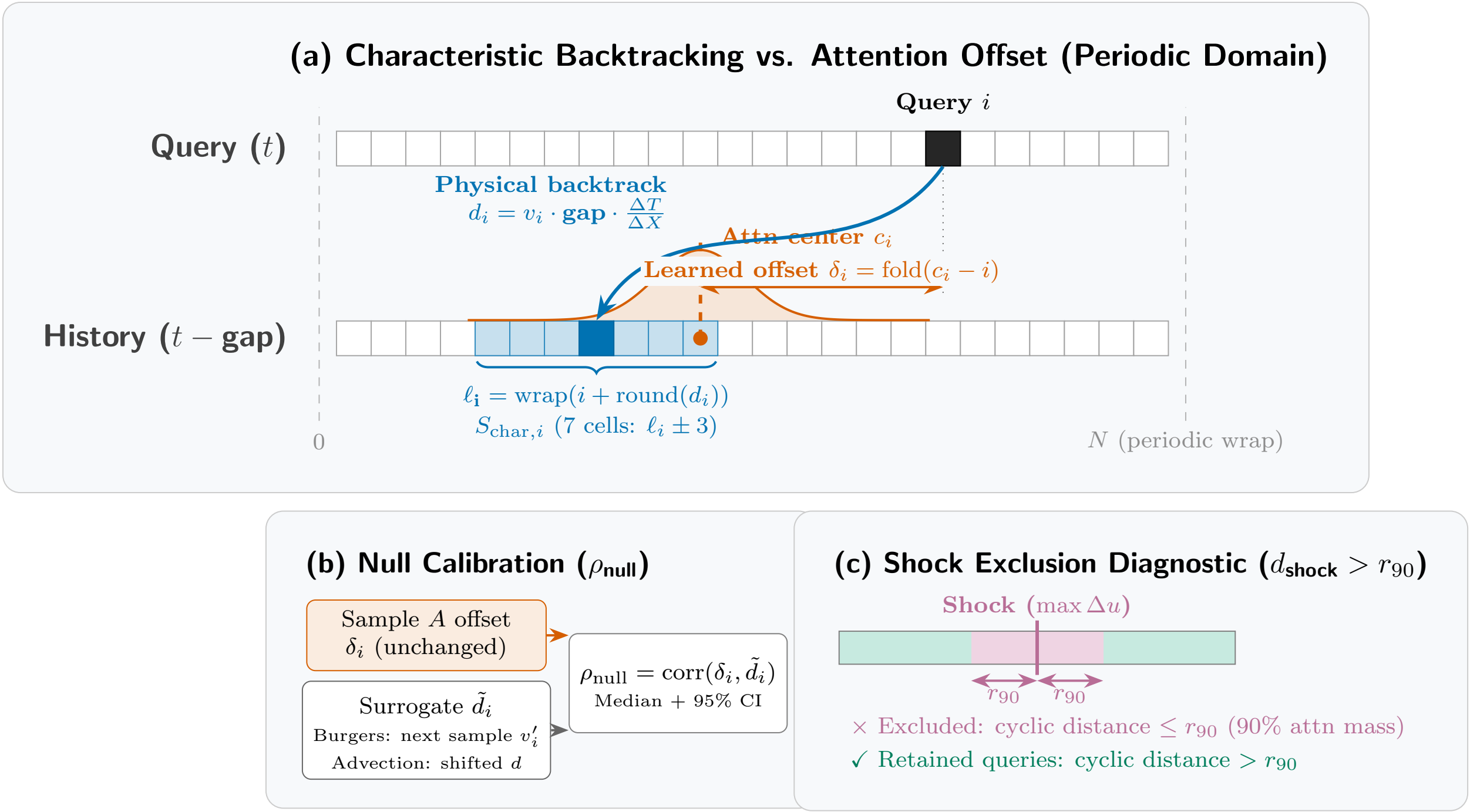

\paragraph{Interventions.}
\label{sec:interventions}
The interventions replace or mask attention keys and measure the effect
on the prediction. We mask the $S_{\text{char}}$ keys with and without
re-normalization, mask the matched control set $S_{\text{ctrl}}$,
swap values between samples, and replace the per-query top-$k$ keys with
$k=16$ (the uniform expectation is $7/128\approx0.0547$). The reported quantity is $\Delta L_1$ relative to the unmodified model
and the difference $\Delta L_1(S_{\text{char}})-\Delta L_1(S_{\text{ctrl}})$.
The ratio is the median of the per-sample ratio with a paired-bootstrap
$95\%$ confidence interval; samples with
$|\Delta L_1(S_{\text{ctrl}})|\le10^{-12}$ are skipped and counted. No
$\epsilon$-shifted ratio is used. Three behavioral checks complement the
key-set interventions: uniform-attention replacement, cross-sample
average-attention swap, and the coverage radius $r_{90}$.

\paragraph{Pre-registered criteria.}
\label{sec:criteria}
Four criteria are frozen per scenario and evaluated across three seeds and 
at least two of three seeds must satisfy them. C1--C3 ask whether
attention causally depends on $S_{\text{char}}$ and C4 asks whether the
attended offset aligns with the characteristic displacement.

\begin{enumerate}[label=\textbf{C\arabic*}, leftmargin=*]
  \item \textbf{Mask-mass enrichment.} The masked attention mass on
  $S_{\text{char}}$, relative to the uniform-attention control, exceeds
  $1$ with confidence lower bound above $1$.
  \item \textbf{Intervention.} $\Delta L_1(S_{\text{char}}) \gg
  \Delta L_1(S_{\text{ctrl}})$ in the non-renormalized setting, with the
  paired-bootstrap confidence lower bound above $0$ for the difference
  $\Delta L_1(S_{\text{char}})-\Delta L_1(S_{\text{ctrl}})$ and above $1$
  for the per-sample ratio
  $\Delta L_1(S_{\text{char}})/\Delta L_1(S_{\text{ctrl}})$; samples with
  $|\Delta L_1(S_{\text{ctrl}})|\le10^{-12}$ are skipped and counted.
  \item \textbf{Top-16 enrichment.} The fraction of top-16 attention
  falling in $S_{\text{char}}$ is significantly above the uniform
  expectation $7/128 \approx 0.0547$.
  \item \textbf{Offset correlation.} $\rho > 0.5$ and
  $\rho_{\text{null}} \le 0.2$.
\end{enumerate}

For a scenario with two distinct temporal gap regimes, the pre-registered
verdict additionally requires directional consistency across both regimes:
at least two of three seeds must satisfy C1--C4, and at least two of three
must satisfy the revised per-query alternative directional criterion in
both gap groups (the fraction of queries with
$|\delta_i - d_i| < |\delta_i - \mathrm{roll}(d)_i|$ above $0.5$ and a
positive median sign ratio). Otherwise the scenario verdict is negative.

C4 is a per-query correlation and degenerates when $d$ is
piecewise constant; the alternative criterion for that case is given
below.
For piecewise-constant displacement fields the per-query Spearman test
degenerates: within each plateau $d$ has zero variance, so the statistic
is dominated by ties and by a few transition queries, and a rolled copy
of a two-plateau field can have almost the same plateau mass as the true
field. We therefore use a pre-registered alternative criterion that
reports $|\bar\delta-\bar d|$ per gap against the null, the sign ratio
$\bar\delta/\bar d$, and the slope of mean$|\delta|$ against mean$|d|$
as a function of gap.

\section{Does attention track characteristic lines?}
\label{sec:core}

\subsection{Training sufficiency and baseline}
\label{sec:training}

Before asking where attention looks, we verify that the model is trained
to convergence, that its accuracy is in the same range as a matched
convolution control, and that it actually uses attention.

\paragraph{Training.}
Models are trained for 400 epochs without any early stopping across three
seeds. Indeed, early stopping with patience $10$ stopped before convergence and
produced underfit checkpoints, so we use this fixed budget for all
comparisons. Training and validation losses decrease over the full budget (with
epoch-to-epoch noise, but no upward drift) and show no sign of
overfitting; at 400 epochs the validation $L_1$ is $0.00317 / 0.00296 /
0.00339$ across the three seeds (final train MSE $7.68/7.66/7.84\times
10^{-5}$). The checkpoints used below are taken at the end of the budget.

\paragraph{Accuracy.}
\label{sec:baseline}
The trained model reaches a validation $L_1$ of $0.00317 \pm 0.00021$
(mean $\pm$ std over 3 seeds at 400 epochs). For reference,  we also
train a parameter-matched convolution control under the same protocol. We report that the
learned-to-conv ratio is $1.057 \pm 0.038$ on strong shocks and
$1.193 \pm 0.130$ on rarefactions at 400 epochs (Table~\ref{tab:perf}),
i.e.\ the two are close, with the learned model slightly higher. We do
not read this as a performance claim in either direction: the difference
may be statistical or budget-related, and the question of this paper is
not whether attention beats convolution. The convolution control is used
only to check that the learned model is not an outlier in accuracy.
On the extrapolation gaps $\{48,64\}$ the ratio is $0.75 \pm 0.20$ /
$0.77 \pm 0.42$, exploratory only.

\begin{table}[t]
\centering
\caption{Learned vs.\ conv\_k9 ratios (lower is better). Same data, same budget.}
\label{tab:perf}
\begin{tabular}{lcc}
\toprule
Budget & strong shock & rarefaction \\
\midrule
200 epochs & $1.279 \pm 0.086$ & $1.397 \pm 0.114$ \\
400 epochs & $1.057 \pm 0.038$ & $1.193 \pm 0.130$ \\
\bottomrule
\end{tabular}
\end{table}

\paragraph{Attention is used.}
We also do a uniform-attention replacement, raising $L_1$ from 0.0096 to
0.339 / 0.477 / 0.349; a cross-sample attention swap raises it by
$4.08$--$7.89\times$; the $90\%$ coverage radius is 14--18 cells against
$\pm 4$ for conv\_k9 (Table~\ref{tab:attention-used}). Attention is not a
bypass or a decoration: it is used, and its receptive field differs from
the convolution control.

\begin{table}[t]
\centering
\caption{Behavioral checks. All 3 seeds.}
\label{tab:attention-used}
\begin{tabular}{lc}
\toprule
Check & Result \\
\midrule
Uniform-attention replacement & $L_1$: 0.0096 $\to$ 0.339 / 0.477 / 0.349 \\
Cross-sample attention swap & $L_1$: 4.08 / 4.46 / 7.89 $\times$ \\
90\% coverage radius & 14--18 cells (conv\_k9: $\pm 4$) \\
\bottomrule
\end{tabular}
\end{table}

The $0.0096$ baseline in Table~\ref{tab:attention-used} is the
unmodified-model $L_1$ on the strong-shock training-in-gap diagnostic set
($n=80$ per seed, 200-epoch checkpoints), not the full validation $L_1$ of
$0.00317$ at 400 epochs reported in Section~\ref{sec:training}. The
$0.0096$ baseline is a per-seed value (s0: $0.009562$, s1: $0.009632$;
s2: $0.011188$), not the three-seed mean ($0.010127$).

\subsection{Full and partial tracking on Burgers}
\label{sec:burgers}

\begin{figure}[t]
\centering
\includegraphics[width=\textwidth]{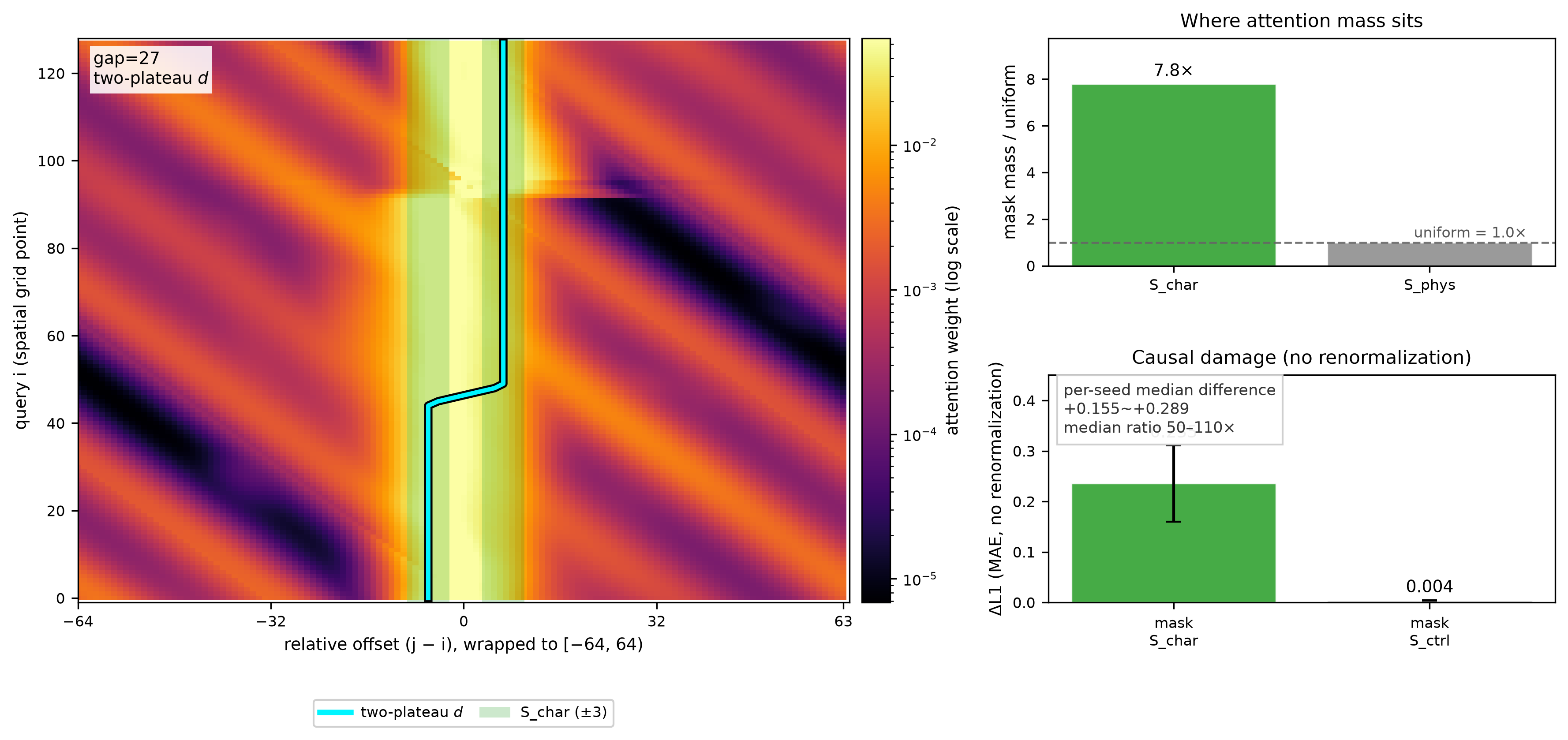}
\caption{Attention on multi-jump and single-Riemann Burgers. Left: relative
offset view of the averaged attention for one sample (gap $27$), with the
two-plateau displacement $d$ and the characteristic key set
$S_{\text{char}}$ ($\pm3$) overlaid. Right: masked attention mass
relative to uniform ($S_{\text{char}}$ vs.\ $S_{\text{phys}}$, top) and
the causal damage under non-renormalized masking of $S_{\text{char}}$ vs.\
$S_{\text{ctrl}}$ (bottom).}
\label{fig:burgers-tracking}
\end{figure}

\paragraph{Multi-jump strong shock: full tracking.}
Figure~\ref{fig:burgers-tracking} summarizes the offset view and the
masking results. On multi-jump strong-shock test samples, masking the characteristic key
set $S_{\text{char}}$ raises the $L_1$ error $57$--$263\times$ more than
masking the matched control $S_{\text{ctrl}}$ (point-estimate median),
the masked attention mass on $S_{\text{char}}$ is $7.1$--$8.3\times$ the
uniform baseline (CI lower bound $\ge 6.8$), and the top-$16$ attention
falls in $S_{\text{char}}$ at $\approx 40\%$ against the uniform
expectation $5.5\%$ (80/80 samples above expectation). The attended
offset correlates with the characteristic displacement (Spearman
$\rho=+0.608\pm0.091$ across three seeds). All four
pre-registered criteria are met by $2/3$ seeds
(Table~\ref{tab:burgers-criteria}); the remaining seed (s1) fails only
the renormalized-ratio CI lower bound because 57/80 samples have
$|\Delta L_1^{\text{ctrl}}| < 10^{-4}$ (near-zero denominator), and its
effect size is the largest of the three. This is a
statistical artifact, not a mechanism difference.\footnote{Two
descriptive notes: non-renormalized masking hurts more than renormalized
(the ratio of non-renormalized to renormalized damage is
$2.99/3.06/6.74$ across the three seeds), and $S_{\text{char}}$
overlaps $S_{\text{phys}}$ by only $12$--$15\%$.}

\begin{table}[t]
\centering
\caption{Pre-registered criteria on the Burgers scenarios. Each entry is
the number of seeds satisfying the criterion out of three.}
\label{tab:burgers-criteria}
\begin{tabular}{lcc}
\toprule
Criterion & multi-jump strong shock & single Riemann \\
\midrule
C1 mask-mass enrichment & $3/3$ & $3/3$ (shock and rarefaction) \\
C2 intervention & $3/3$ & $3/3$ (shock and rarefaction) \\
C3 top-16 enrichment & $3/3$ & $3/3$ (shock and rarefaction) \\
C4 offset correlation & $2/3$ & $1/3$ (shock), $0/3$ (rarefaction) \\
\bottomrule
\end{tabular}
\end{table}

\paragraph{Single Riemann: partial tracking.}
The single-Riemann cases are the periodic two-state initial conditions
defined in Section~\ref{sec:task}: one prescribed interface at $x_0$ with
a retained seam jump at $x=0$, split into shock ($u_L>u_R$) and
rarefaction ($u_L<u_R$).
C1--C3 pass $3/3$ on both scenarios
(Table~\ref{tab:burgers-criteria}): attention causally depends on
$S_{\text{char}}$. C4 fails (shock $1/3$, rarefaction $0/3$); the
near-zero-denominator artifact clause was not triggered. In single
Riemann, $u$ is piecewise constant, so $d_i$ is a two-plateau plus
narrow-transition profile: tie\_frac\_max $\approx 0.49$,
$n_{\text{unique}} \approx 54/128$, std($d$) median only $1.50$ cells
(shock) / $1.10$ cells (rarefaction). Within a plateau $d$ has zero
variance, so per-query Spearman degenerates to a high-variance binary
statistic; with identical data across seeds, $\rho$ fluctuates between
$0.351$ and $0.669$. The per-seed shock correlations are
$\rho = 0.669 / 0.351 / 0.648$ for s0/s1/s2, with only s0 satisfying both
$\rho>0.5$ and $\rho_{\text{null}}\le0.2$; the rarefaction correlations are
$\rho = 0.259 / 0.542 / 0.121$, none satisfying the composite criterion.
The s2 $\rho_{\text{null}} = 0.369$ comes from
spatial alignment of the two-plateau $d$ structure: top-5 pairs have
spearman$(d_i,d_j) = 0.36$--$0.91$, and across all pairs
corr(spearman$(d_i,d_j)$, $\rho_{\text{null}}$) $= 0.625$. Note that
s2's $\rho_{\text{null}} = 0.369$ also exceeds the C4 threshold of $0.2$,
so C4 fails on s2 for both reasons. Rarefaction
has median fan width only $11.6/128 \approx 9\%$, so it degenerates the
same way. This is statistical degeneration, not ``trained without seeing
it'': single shock is in-distribution, with 32/66 training single-step
samples covering this regime.

Across all $9$ shock seed $\times$ gap-bin combinations, $|\bar\delta - \bar d|$ is
closer to true $d$ than to the null (e.g., s0: 0.27/1.36/2.11 vs.\ null
0.84/2.29/3.83), so the direction holds. A complete seed-by-gap-bin
breakdown gives $|\bar\delta-\bar d| < |\bar\delta-\bar d_{\text{null}}|$
in $9/9$ shock combinations ($3$ seeds $\times$ $3$ gap bins) and $18/18$
combinations including rarefaction (Table~\ref{tab:riemann-alt}). The scaling does not:
mean$|\delta|$ vs.\ gap slope is $\approx 0$ ($-0.02$ to $+0.06$)
against mean$|d|$ $+0.228$ cells/unit, and the sign ratio
$\bar\delta/\bar d$ stabilizes at $0.3$--$0.6$ for large gap bins.
Attention offset has the right direction but is only $30$--$60\%$ of the
characteristic displacement and does not scale with gap. We therefore
call this \emph{partial} tracking: causal dependence on $S_{\text{char}}$
holds, but the per-query landing point is only partially accurate.
A follow-up per-plateau gap-scaling slope test (Gate-7, pre-registered; Appendix~\ref{app:gate7_attribution}) bypasses the C4 tie-degeneracy and excludes the diagnostic-artifact explanation (H1) in all three seeds ($\beta_s=0.15$--$0.57$, $R_s=0.29$--$0.80$, sign ratio $0.78$--$0.93$). The remaining attribution remains inconclusive (H2/H3/H4 not separable): weight-space oracle interventions fail their positive control on multi-jump Burgers ($3.7$--$25\times$ damage), so the associated headroom estimates are invalid and we do not use them to assign a cause.

\subsection{Variable-coefficient advection: gap-dependent tracking}
\label{sec:varcoef}
The Burgers results establish tracking on a nonlinear hyperbolic PDE. Now comes a natural question: whether the effect is specific to shocks, to the
nonlinearity, or to the large displacement magnitude in the multi-jump
scenarios. We therefore test a second hyperbolic conservation law that
removes all these three: variable-coefficient linear advection
$u_t + c(x) u_x = 0$, which is linear, has no shocks, and whose
characteristic map is known analytically. The scenario also tests a
regime in which the characteristic displacement can be small (short
gaps), so the tracking boundary can be probed in both directions.

\paragraph{Setup.}
We consider the variable-coefficient linear advection equation $u_t + c(x)u_x = 0$ on a periodic domain discretized with $N_x = 128$ grid points, with the wave speed $c(x) = 1 + 0.5\sin(2\pi x)$ strictly positive. Ground-truth solutions are generated via the method of characteristics, $u(x, \tau) = u_0(\phi_{-\tau}(x))$, where the backward flow map $\phi_{-\tau}$ is integrated using RK4 (achieving a maximum spatial error of $3.4 \times 10^{-4}$ cells). Models are trained from scratch on multi-frequency Fourier initial conditions ($k \in \{1, \dots, 16\}$) for 200 epochs across 3 random seeds for both the learned operator and \texttt{conv\_k9}, using the same hyperparameter configuration as the Burgers' equation experiments.

\paragraph{Performance argues against a pure translation kernel.}
The learned model achieves a best validation $L_1$ error of $0.0045$--$0.0048$, substantially outperforming \texttt{conv\_k9} ($0.0070$--$0.0072$). This advantage is particularly pronounced over long time horizons (large step gaps), where the learned model maintains a clear lead, reducing the error relative to \texttt{conv\_k9} to a ratio of $0.63$--$0.74$ in the extrapolation regime ($\Delta t \in \{48, 64\}$) and approximately $0.31$ within the training horizon. This accuracy advantage is specific to the variable-coefficient advection scenario and does not carry over to Burgers, where the learned model nearly matches \texttt{conv\_k9} (Section~\ref{sec:baseline}); it is therefore not read as evidence of a general performance gain.

\paragraph{Main criteria.}
\begin{itemize}
    \item \textbf{C1 (Characteristic mass concentration):} The attention mass within the characteristic window $S_{\text{char}}$ reaches $8.6$--$9.7\times$ that of a uniform baseline (95\% CI lower bound: $8.4$--$9.3\times$), passing across all $3/3$ seeds.
    \item \textbf{C2 (Characteristic vs.\ control masking):} Masking $S_{\text{char}}$ induces a substantially larger degradation than masking the control region $S_{\text{ctrl}}$ (evaluated without renormalization; median difference $\approx 0.42$, CI lower bound $> 0.39$), holding across all $3/3$ seeds with no near-zero denominator artifacts.
    \item \textbf{C3 (Top-$k$ mass concentration):} The top-16 entries within $S_{\text{char}}$ account for $\approx 0.41$--$0.43$ of the total mass (compared to $0.055$ under a uniform distribution), satisfied across all $3/3$ seeds.
    \item \textbf{C4 (Overall correlation $\rho > 0.5$):} Passed in $2/3$ seeds (Seed 0: $\rho = 0.507$; Seed 2: $\rho = 0.638$), while Seed 1 ($\rho = 0.445$) falls marginally below the threshold yet exhibits the same positive trend.
    The paired null correlations are $\rho_{\text{null}} = -0.087 / 0.050 / -0.105$ for Seeds 0/1/2, all $\le 0.2$, so the $\rho_{\text{null}}$ half of the composite C4 criterion holds in $3/3$ seeds and the C4 failures come solely from $\rho > 0.5$.
\end{itemize}

\paragraph{Alternative criterion (stratified by step gap).}
Evaluating performance stratified by temporal gap reveals two distinct regimes:
\begin{itemize}
    \item \textbf{Intermediate-to-large gaps ($9$--$32$):} The model exhibits strong characteristic tracking across all seeds ($\rho = +0.72$ to $+0.78$, slope $\beta \approx 0.49$--$1.04$), with a magnitude ratio of $0.73$--$0.82$ indicating near-complete tracking.
    \item \textbf{Small gaps ($1$--$8$):} The correlation reverses sign consistently across seeds ($\rho = -0.69$ to $-0.85$), occurring in the sub-cell displacement regime where $|d| < 0.5$ cells.
\end{itemize}

\paragraph{Verdict.}
Under our pre-registered criterion which requires directional consistency across both temporal gap regimes, the verdict is \emph{negative}: characteristic-line tracking in this PDE is \emph{regime-dependent}, exhibiting strong alignment at large gaps but sign reversal at small gaps. Consequently, we refrain from claiming strong universality or strictly excluding translation kernels; instead, we report this gap-dependent tracking boundary as our primary finding.

\paragraph{Descriptive analysis.}
Beyond the pre-registered test, post-hoc inspection reveals that this regime dependence manifests as an outright sign reversal rather than mere attenuation. Across the three seeds, the per-gap median correlation $\rho(\delta, d)$ shifts from negative in the short-gap regime ($-0.803$, $-0.846$, and $-0.685$ for gaps $1$--$8$) to strongly positive in the long-gap regime ($+0.753$, $+0.778$, and $+0.716$ for gaps $9$--$32$). Correspondingly, the regression slope of $\delta$ on $d$ transitions from negative at small gaps ($-4.27$, $-5.08$, and $-2.81$) to positive at large gaps ($0.54$, $0.49$, and $1.04$). Physically, short gaps correspond to sub-grid or near-grid-scale displacements (mean $|d| \approx 1.10$ cells, compared to $6.96$ cells for gaps $9$--$32$), placing the $1$--$8$ bin near the spatial discretization and rounding resolution limit. Consistent with this resolution limit, the revised per-query directional criterion is satisfied in the long-gap group ($0.923$, $0.758$, and $0.824$) but fails in the short-gap group ($0.034$, $0.000$, and $0.310$).

\section{Boundaries and discussion}
\label{sec:boundaries}

The tracking effect is real but bounded, and the boundaries are
informative rather than incidental. The effect on multi-jump Burgers is
full, with two of three seeds meeting all four pre-registered criteria
and the remaining seed failing only through a near-zero control
denominator. On single Riemann problem, the causal dependence holds (C1--C3 pass
$3/3$) but the per-query landing point is only partially accurate: the
direction is correct, the magnitude is $30$--$60\%$ of the characteristic
displacement, and it does not scale with gap. On variable-coefficient
advection the effect is gap-dependent: strong for gaps $9$--$32$,
sign-reversed for gaps $1$--$8$, with a smooth zero crossing shared
across seeds. These are boundaries of the effect, not failures of the
model, and they argue against reading the result as a universal property
of attention on hyperbolic PDEs.

Two measurement boundaries should be kept in view. First, the
pre-registered C4 (per-query Spearman) degenerates when $d$ is piecewise
constant (single Riemann) or when the fan width is small ($\approx 9\%$
for rarefaction), and the alternative criterion is used there. Second,
the alternative criterion itself was revised: the original
``$|\bar\delta-\bar d|$ vs.\ roll'' version is mathematically degenerate
under circular shift, and the per-query version was recorded before
re-running. Ratio statistics are also unstable when the control
intervention is near zero (s1: 57/80 samples
$|\Delta L_1^{\text{ctrl}}|<10^{-4}$), so future work should report
differences or regularized denominators alongside the ratio. A follow-up per-plateau slope test rules out the tie-degeneracy artifact (H1) in all three seeds, but the residual contraction remains unattributed. Follow-up weight-space oracle interventions are not a valid headroom measurement in this architecture: even on multi-jump Burgers, where masking establishes causal characteristic tracking, any weight-space routing perturbation causes $3.7$--$25\times$ damage. We therefore treat the attribution of single-Riemann partial tracking as inconclusive. A value-oracle intervention would require a new pre-registered experiment (Appendix~\ref{app:gate7_attribution}).

The cost of the learned model is $O(S^2)$ attention and slower
optimization without a local inductive bias: the learned-to-conv ratio
is $1.279/1.397$ at 200 epochs and $1.057/1.193$ at 400 epochs
(Table~\ref{tab:perf}); against the 60-epoch conv checkpoint the ratio
is $0.682/0.783$, reflecting underfitting of the short-budget control,
so both training-budget dependence and early-stopping sensitivity are
present. The benefits are almost equal
performance, a $14$--$18$ cell data-dependent receptive field against
$\pm 4$ for conv($k9$), causal characteristic-line backtracking, and a
weak positive extrapolation signal that remains exploratory. Taken
together, the current benefits are mainly behavioral and
interpretability-related; a performance advantage over convolution is
not established, and if causal backtracking is the selling point, the
gap-dependence in variable-coefficient advection is part of the story.

The opposite signs of the learned-to-conv accuracy difference across the two
PDEs remain unexplained: local convolution can match attention on Burgers
even though attention tracks characteristics there, whereas attention wins
on variable-coefficient advection. Whether characteristic backtracking is a
performance source or a by-product is therefore still open. A testable
hypothesis is that the advantage appears only when the required displacement
exceeds the reach of a small local kernel; isolating this from training
budget requires matched kernel-width and budget ablations on both PDEs.
\section{Conclusion}
\label{sec:conclusion}

On inviscid Burgers, causal interventions show that attention is used and
that its key selection follows characteristic-line backtracking. On
multi-jump strong shocks, masking $S_{\text{char}}$ raises the $L_1$ error
$57$--$263\times$ more than a mass-matched control, the attended offset
correlates with the characteristic displacement
($\rho=+0.608\pm0.091$ across three seeds), and $2/3$ seeds satisfy all
four pre-registered criteria, with the third failing only through a
near-zero control denominator. This tracking is scenario-dependent rather
than universal: single-Riemann cases exhibit causal dependence with only
partial landing accuracy, and variable-coefficient advection shows strong
tracking at gaps $9$--$32$ but sign reversal at gaps $1$--$8$. At the
same time, the learned model nearly matches a parameter-matched
conv($k9$) control in accuracy without establishing a performance
advantage, while offering a wider data-dependent receptive field. The
contribution is therefore a causal account of characteristic-line
backtracking in attention, bounded by the scenarios and gaps where the
effect holds and fails.

These boundaries carry a practical lesson: if characteristic structure is
to be exploited in PDE surrogates, it should be injected explicitly
rather than left to attention to discover on its own. The sign reversal in
the short-gap regime further suggests choosing the mechanism according
to the displacement scale, favoring local operators when characteristic
motion is at or below the grid-resolution limit and reserving
backtracking-oriented mechanisms for resolved displacements.
\bibliographystyle{plainnat}
\begin{sloppypar}
\hbadness=10000
\bibliography{refs}
\end{sloppypar}

\appendix
This is a working draft: file paths in the appendix refer to the project
repository and the frozen protocol files; they will be replaced by
supplementary-material references in the submission version.

\section{Pre-registration and criteria}
Frozen criteria and revision records are in \path{configs/protocol.md}
(\S11--\S16, including the \S9b alternative-criterion revision) and
\path{docs/WORKING_DOC.md}. Gate-4/Prompt-A results are recorded in
\path{results/gate4/gate4_schar.md} and
\path{results/promptA/gate5_id_single.md}; the frozen Gate-6 verdict is
recorded in \path{results/gate6_varcoef/gate6_varcoef.md} (negative:
gap-dependent tracking). The Gate-7 follow-up preregistration and result
are recorded in \path{results/gate7_partial_tracking/gate7_prereg.md} and
\path{results/gate7_partial_tracking/gate7_results.md} (Step A excludes H1;
M6 positive control fails, headroom invalid; label inconclusive).

\section{Per-seed tables}
Per-seed Gate-4 numbers are in \path{results/gate4/gate4_schar.md} and
\path{results/gate4/gate4_schar.json}; Prompt-A in
\path{results/promptA/gate5_id_single.md}/\path{.json}; variable-coefficient
advection in \path{results/gate6_varcoef/gate6_varcoef.md}/\path{.json};
Gate-7 follow-up in \path{results/gate7_partial_tracking/gate7_results.md}/\path{.json}.

\section{Single-Riemann alternative criterion by seed and gap bin}
Table~\ref{tab:riemann-alt} reports the per-seed, per-gap-bin median
$|\bar\delta-\bar d|$ against the same quantity computed with the
cross-sample null displacement $\bar d_{\text{null}}$
(\path{results/promptA/gate5_cond4_diag.json}); null values are in
parentheses.

\begin{table}[t]
\centering
\caption{Single-Riemann alternative criterion: median $|\bar\delta-\bar d|$
(null in parentheses), in grid cells, by seed and gap bin.}
\label{tab:riemann-alt}
\begin{tabular}{lccc}
\toprule
Scenario / seed & gaps 1--8 & gaps 9--16 & gaps 17--32 \\
\midrule
shock s0 & $0.27$ ($0.84$) & $1.36$ ($2.29$) & $2.11$ ($3.83$) \\
shock s1 & $0.28$ ($0.76$) & $1.32$ ($1.99$) & $2.41$ ($4.03$) \\
shock s2 & $0.77$ ($1.38$) & $0.83$ ($1.92$) & $1.98$ ($4.76$) \\
rarefaction s0 & $0.48$ ($1.07$) & $1.35$ ($3.26$) & $3.13$ ($4.39$) \\
rarefaction s1 & $0.51$ ($1.00$) & $1.77$ ($3.36$) & $3.99$ ($4.84$) \\
rarefaction s2 & $0.92$ ($1.37$) & $0.85$ ($3.62$) & $1.71$ ($4.75$) \\
\bottomrule
\end{tabular}
\end{table}

\section{Gate-7 follow-up: attribution of single-Riemann partial tracking}
\label{app:gate7_attribution}

This appendix records the pre-registered Gate-7 follow-up
(\path{results/gate7_partial_tracking/gate7_prereg.md}; frozen before any
Gate-7 number was produced) and its outcome
(\path{results/gate7_partial_tracking/gate7_results.md}). No new training,
no data regeneration, no hyperparameter/architecture change, and no change
to the frozen primary metric (teacher $L_1$ MAE) or the frozen Gate-4/Gate-6
criteria were made. S-shock and S-rarefaction are reported separately; the
multi-jump strong-shock (M) scenario is used only as the harness positive
control.

\paragraph{Pre-registered decision rule.}
Step A tests H1 (diagnostic/statistical degeneration): per-side gap-scaling
slope $\beta_s$ and magnitude ratio $R_s$ (plateau-excluded, side-split;
exclusion radius $3$, with $\{2,3,5\}$ sensitivity reported as descriptive
only) decide whether C4 degeneration explains the partial-tracking reading.
Step B/C would attribute the residual contraction only through a
weight-space oracle intervention whose positive control passes on M
($h_M$ 95\% CI lower bound $>0.20$) and whose S headroom is interpretable.
If the positive control fails, headroom numbers are invalid and the
attribution is inconclusive (pre-registration \S6.3/\S9.4/R5/R7).

\paragraph{Step A result (H1 excluded).}
H1 is falsified in $3/3$ seeds for both S-shock and S-rarefaction: partial
tracking is real, not a two-plateau/tie-degeneracy artifact. Per-side
$\beta_s$ is direction-correct but below the full-tracking band
($[0.75,1.25]$), and $R_s$ remains contracted (Table~\ref{tab:gate7-stepA}).
The sign ratio is high ($0.78$--$0.93$), consistent with direction-correct
but magnitude-contracted tracking.

\begin{table}[t]
\centering
\caption{Gate-7 Step A (per-seed, then mean$\pm$std over seeds). $\beta_s$:
per-side gap-scaling slope; $R_s$: per-side magnitude ratio (median
$|\mathrm{mean}(\delta_s)|/|d_s|$); sign ratio excludes $|d_i|<0.5$.
Full tracking would require $\beta_s\!\approx\!1$, $R_s\!\approx\!1$.}
\label{tab:gate7-stepA}
\small
\begin{tabular}{llcccccc}
\toprule
Scene & Seed & $\beta_L$ & $\beta_R$ & $R_L$ & $R_R$ & sign ratio & H1 full? \\
\midrule
S-shock & s0 & 0.233 & 0.299 & 0.373 & 0.339 & 0.925 & no \\
S-shock & s1 & 0.171 & 0.221 & 0.434 & 0.392 & 0.805 & no \\
S-shock & s2 & 0.569 & 0.487 & 0.796 & 0.678 & 0.913 & no \\
S-shock & mean$\pm$std & 0.324$\pm$0.175 & 0.336$\pm$0.112 & 0.534$\pm$0.187 & 0.470$\pm$0.149 & 0.881$\pm$0.054 & 0/3 \\
\midrule
S-rarefaction & s0 & 0.228 & 0.382 & 0.298 & 0.344 & 0.866 & no \\
S-rarefaction & s1 & 0.312 & 0.146 & 0.449 & 0.290 & 0.880 & no \\
S-rarefaction & s2 & 0.495 & 0.409 & 0.592 & 0.375 & 0.852 & no \\
S-rarefaction & mean$\pm$std & 0.345$\pm$0.111 & 0.312$\pm$0.118 & 0.446$\pm$0.120 & 0.336$\pm$0.035 & 0.866$\pm$0.011 & 0/3 \\
\bottomrule
\end{tabular}
\end{table}

\paragraph{Step B/C: positive control failed, headroom invalid.}
The weight-space oracle replacement (frozen: soft Gaussian, $\sigma_o=0.75$,
full-set, row-normalized; O\_side window-uniform) fails its M positive
control: on M strong-shock, where masking already establishes causal
characteristic tracking, every seed/scene headroom value is negative and the
pooled $h_M$ 95\% CI lower bound is $-8.79$ ($\ll 0.20$). Oracle replacement
increases $L_1$ by about $5.8$--$13.6\times$ on every seed$\times$scene,
including M. Therefore all M6 headroom numbers and Step B/C attribution
branches are \textbf{INVALID} and are retained only for record; they are not
used as evidence for task-intrinsic, capacity, or architecture causes.
The failure is a positive-control failure of this intervention family, not a
claim that attention is unused: it is consistent with learned attention rows
being strongly load-bearing under weight-space perturbation.

\paragraph{Auxiliary diagnostics (descriptive only).}
M7/M8/M9 are reported as auxiliary and are not used as causal attribution
evidence. M7 (offset-sensitivity curve): shifting the oracle center by
$\Delta$ cells gives nearly the same damage curve on S and M
($\Delta=4$: S-shock $21.9\times$, S-rarefaction $20.3\times$, M
$20.3\times$ mean $L_1(\Delta)/{L_1}_{\mathrm{base}}$), so the curve has no
scene-discrimination power; $\Delta=1$ already causes $7$--$16\times$
damage. M8 (representation probe, auxiliary): ridge 5-fold CV decodes $d$
with $R^2_d\!\approx\!0.995$--$0.998$ (side accuracy $\approx0.56$--$0.72$),
while $\beta_s<1$; this indicates representation--routing decoupling as a
descriptive observation, not causal evidence. M9 (L1, descriptive): on M
strong-shock, learned $\approx 0.0096$--$0.0112$, conv9
$\approx 0.0073$--$0.0083$, mlp $\approx 0.0636$--$0.0643$, uniform
$\approx 0.0824$--$0.0846$ (MAE); on S, learned $\approx$ conv9 and both
are far below mlp/uniform (e.g. shock learned $0.0051$--$0.0060$ vs.
conv9 $0.0047$--$0.0052$). M9 does not by itself assign H3.

\paragraph{Exploratory repair-family diagnostics (not frozen).}
The preregistration records exploratory debugging runs (seed0, $n=20$,
session diagnostics, not frozen artifacts) after the M6 failure:
layer-2-only oracle replacement ($\sim 3.7\times/3.8\times$ S/M damage),
tilted $w\!\odot\!O^\beta$ ($\beta\in\{0.5,1,2\}$, $\sim 7$--$10\times/5$--$7\times$),
row-roll by $\pm4$ cells ($\sim 8$--$20\times/9$--$22\times$), and
model-own layer/head-mean attention control ($\sim 4$--$25\times$ on M).
These are recorded only as failure-mechanism context; they are not frozen
products and do not rescue the pre-registered decision branch.

\paragraph{Label and non-rescue.}
The Gate-7 attribution label is \textbf{inconclusive}. We do not perform a
value-oracle rescue inside Gate-7 because that would change the intervention
family after the frozen decision rule; a value-oracle test requires a new
pre-registered Gate-8. No preregistration-invalidation clause beyond the
recorded M6 positive-control failure was triggered; the original raw outputs
are retained with the invalid-headroom annotation.

\section{Reproducibility}
\sloppy
Key scripts include \path{scripts/pitt_tau/gate4_schar.py},
\path{scripts/pitt_tau/promptA_single_riemann.py},
\path{scripts/pitt_tau/gate3_extra_E.py},
\path{scripts/pitt_tau/gate7_partial_tracking.py}, and the Gate-6
training/diagnostic scripts under \path{scripts/} and
\path{results/gate6_varcoef/}. Seeds are $0,1,2$; training-in gaps
$\{1..32\}\setminus\{7,8,19,20\}$, interpolation $\{7,8,19,20\}$,
extrapolation $\{48,64\}$; variable-coefficient flow-map precision is
documented in \path{results/gate6_varcoef/gate6_varcoef.md}
(RK4, $N_{\mathrm{sub}}=256$/frame, max $|\Delta|=0.00034$ cells). Gate-7
is inference-only (no retraining) and uses frozen checkpoints/data listed in
\path{results/gate7_partial_tracking/gate7_prereg.md}.

\end{document}